%% file: main.tex
\documentclass[conference]{IEEEtran}
\IEEEoverridecommandlockouts
\usepackage{cite}
\usepackage{amsmath,amssymb,amsfonts}
\usepackage{algorithmic}
\usepackage{graphicx}
\usepackage{textcomp}
\usepackage{multirow}
\usepackage{xcolor}
\usepackage{todonotes}

\def\BibTeX{{\rm B\kern-.05em{\sc i\kern-.025em b}\kern-.08em
    T\kern-.1667em\lower.7ex\hbox{E}\kern-.125emX}}

\AtBeginDocument{\bstctlcite{BSTcontrol}}

\makeatletter
\def\@IEEEauthorblockconfadjspace{-0.5cm}
\makeatother

\begin{document}
\bstctlcite{BSTcontrol}


\title{Accelerating Complex-valued Uncertainty Estimation via Sparsity Exploration and Exploitation\\

\author{
\IEEEauthorblockN{
Zehuan Zhang$^{1}$,
Quan Deng$^{1,2}$,
Wenxi Gao$^{1}$,
Hao Mark Chen$^{1}$,\\
Andreas Wetscherek$^{4}$,
Ce Guo$^{1}$,
Zhiqiang Que$^{1,3}$,
Wayne Luk$^{1}$
}

\IEEEauthorblockA{
$^{1}$Imperial College London \quad
$^{2}$Tsinghua University \quad
$^{3}$University of Bristol\\
$^{4}$Joint Dept of Physics, The Institute of Cancer Research
and The Royal Marsden Hospital, London
}
}

}


\maketitle

\begin{abstract}
Magnetic resonance fingerprinting (MRF) estimates multiple tissue parameters from complex-valued signals and is increasingly explored for quantitative imaging in oncology and radiotherapy. Complex-valued neural networks (CVNNs) process these signals to predict tissue parameters while preserving the coupling between their real and imaginary parts, but their predictions are deterministic and cannot flag unreliable outputs. Bayesian complex-valued neural networks (BayesCVNN) provide uncertainty estimates at the cost of repeated stochastic inference. 
This work presents an algorithm-hardware co-design framework that exploits two types of sparsity in such models: Bayesian-layer sparsity, from making only a subset of layers Bayesian, and activation sparsity, from the dropout operations. 
A sparsity-aware exploration framework jointly searches Bayesian-layer configurations and dropout rates for real and imaginary parts. A customized FPGA accelerator employs column-wise sparse matrix-vector multiplication to turn the explored sparsity into latency reduction, with runtime-adaptable scheduling to accommodate hybrid layer types. Experiments conducted on the AMD VCK190 demonstrate the design achieves 1.09$\times$ to 3.25$\times$ speedup and 9.7$\times$ to 28.8$\times$ lower energy costs compared with GeForce RTX 3090 Ti GPU baselines, while consuming only 11.3\% of the GPU’s power.

\end{abstract}


\input{1_introduction}
\input{2_related_work}
\input{3_1_search}

\input{3_2_compute_engine}

\input{3_3_runtime_adaptive}

\input{4_experiments}

\input{5_conclusion}

\clearpage
\bibliographystyle{IEEEtran}
\bibliography{_reference}

\end{document}

%% file: 1_introduction.tex
\section{Introduction}

Magnetic resonance fingerprinting (MRF) is a quantitative technique that enables the estimation of multiple tissue-specific parameters~\cite{ma2013magnetic, panda2017magnetic}.
This capability is particularly important in oncology and radiotherapy, where quantitative tissue characterization can support tumor assessment and treatment-response monitoring~\cite{ding2021current, van2021quantitative, aldawsari2023role}.
MRF signals are inherently complex-valued, with the
real and imaginary parts, or equivalently the magnitude and phase, jointly
capturing information relevant to tissue properties~\cite{virtue2017better,cole2021analysis}. 
Treating such data as purely
real-valued features weakens their intrinsic structure, leading to unavoidable accuracy loss.
To mitigate this drawback, complex-valued neural networks (CVNNs)~\cite{trabelsi2017deep} have been proposed specifically to handle tasks in complex-valued domains, and they process MRF signals to predict tissue parameter estimates. By keeping the real and imaginary parts coupled, they preserve the phase information that purely real-valued models discard, avoiding notable accuracy loss.

Although CVNNs have achieved promising performance on complex-valued tasks, their predictions are typically deterministic and cannot quantify prediction confidence and reliability, which are particularly important when MRF supports quantitative tissue characterization in oncology and radiotherapy.
In practical scenarios, medical measurements may be corrupted by noise~\cite{kendall2017uncertainties, ovadia2019can, zou2023review}, yet conventional deterministic models give no measure of confidence and can stay overconfident even when the predictions are degraded.
Uncertainty estimation assesses the reliability and trustworthiness of model-assisted results, thereby minimizing harmful risks~\cite{seoni2023application,zou2023review,faghani2023quantifying}. 
To achieve this, Bayesian neural networks (BayesNNs)~\cite{blundell2015weight, kendall2017uncertainties} provide a principled probabilistic approach to perform uncertainty estimates of model predictions.


Among existing Bayesian approximations,
Monte Carlo Dropout is particularly attractive due to its high efficiency for hardware deployment~\cite{gal2016dropout}.
However, uncertainty quantification in
BayesNNs requires multiple stochastic sampling, incurring substantial
computation and memory overheads. To reduce this cost, several BayesNN
hardware accelerators have been
explored~\cite{fan2021high,ferianc2021optimizing,fan2022fpga,fan2023monte, zhang2024accelerating, zhang2024hardware, fan2022accelerating}.
Most of these designs primarily target real-valued neural networks and cannot be directly extended to complex-valued domains, due to the distinct arithmetic rules between real-valued and complex-valued domains.

A recent pioneering work introduces dropout-based Bayesian complex-valued
neural networks (BayesCVNNs), enabling uncertainty estimation for CVNNs and
demonstrating a design flow for identifying model configurations and generating
accelerators~\cite{zhang2026algorithm}. This prior work establishes the feasibility
of constructing and accelerating BayesCVNNs, suggesting their potential for MRF
applications.
It further shows that layer-mixing and part-mixing configurations
can outperform uniform configurations. Nevertheless, dropout operations
introduce sparse computation in layer operations, and the sparsity pattern of
each layer is determined by the dropout rate.  However~\cite{zhang2026algorithm} adopts a fixed dropout rate and does
not explicitly consider the incurred sparsity for identifying
model configurations. Additionally, the proposed hardware
design lacks tailored support for sparsity exploitation.
So considerable optimization potential remains underexplored.

To bridge this research gap, several issues need to be addressed. On the
algorithmic side, the exploration space considering the sparsity is huge. Dropout
introduces activation sparsity, but in the complex domain the real and
imaginary parts may favor non-uniform dropout configurations. Moreover, prior
efforts~\cite{kendall2015bayesian,kristiadi2020being,fan2022accelerating}
suggest that sparsity can also exist in layer settings, where only a subset of
layers need to be Bayesian. It is therefore challenging to determine model
configurations that satisfy diverse application requirements and scenario
constraints by manual efforts in such a huge design space. On the hardware side, dropout requires random dropping operations, introducing unstructured sparsity
patterns that can vary across real and imaginary parts, and across layers. Developing
a tailored hardware architecture to exploit the varied sparsity is difficult.

To address these issues, we propose an algorithm-hardware co-design framework
for \textbf{sparse exploration} and \textbf{sparse exploitation} in
dropout-based BayesCVNNs. We identify two major types
of sparsity: activation sparsity, which is determined by dropout rates, and
Bayesian-layer sparsity, which is determined by the number of Bayesian layers.
Different sparsity settings lead to varied amounts of computation and also
affect algorithmic performance, including accuracy and uncertainty quality. To
identify an effective model configuration for the target scenario, this work
introduces an automatic sparsity-aware exploration framework for
efficient search.

A customized FPGA accelerator, equipped with efficient compute engines and
runtime-adaptable scheduling, is then proposed to exploit the explored
sparsity. At the kernel level, a column-wise matrix-vector
multiplication (MVM) engine is adopted to skip redundant operations and
translate sparsity into actual latency reduction. The compute engine is reused
across the sub-operations of complex-valued layers, significantly mitigating
resource underutilization caused by imbalanced workloads between the real and
imaginary parts. At the scheduling level, an optimized pipeline hides the
weight-loading cost of complex-valued computation and the generation overhead
of dropout masks,
while enabling compatible execution of both
standard layers with dense computation, and Bayesian layers with sparse computation involving multiple sampling.

We make the following contributions in this paper:
\begin{itemize}
    \item Propose an automatic sparsity-aware exploration framework that searches model
    configurations, considering Bayesian-layer sparsity and activation sparsity.

    \item Develop a customized FPGA accelerator with a column-wise computation engine
    for complex-valued layer operations, with runtime-adaptable scheduling to accommodate both standard layers and Bayesian layers.

    \item Conduct comprehensive experiments to demonstrate the effectiveness of sparsity explorations and the efficiency of sparsity exploitation.
\end{itemize}

%% file: 2_related_work.tex
\section{Related Work}\label{sec:related}

\subsection{Magnetic resonance fingerprinting}

MRF is a quantitative imaging framework that estimates multiple tissue parameters from a single acquisition~\cite{ma2013magnetic,panda2017magnetic}. In MRF, each tissue produces a characteristic temporal signal trajectory, often referred to as a fingerprint, which reflects its underlying physical properties. These quantitative results provide a more objective description of tissue properties and may improve tissue characterization and disease assessment~\cite{ding2021current}.
MR fingerprints are inherently complex-valued signals, containing both magnitude and phase information~\cite{virtue2017better,cole2021analysis}. Treating complex data simply as magnitude images or as two independent real-valued channels may weaken the physical structure of the signals~\cite{virtue2017better,cole2021analysis}. Therefore, complex-valued neural networks have been introduced as a more natural method for processing MR fingerprints~\cite{virtue2017better,trabelsi2017deep,cole2021analysis}.



\subsection{Complex-Valued Neural Networks}

CVNNs extend real-valued neural networks by preserving
and transforming real and imaginary parts throughout the model. 
Compared with approaches that represent complex data as two independent real-valued channels, CVNNs can better maintain the algebraic structure of complex-valued signals and the coupling between magnitude and phase.
Prior work has developed complex-valued
convolutions, nonlinearities, normalization layers, and recurrent structures
for signal-processing and imaging applications~\cite{trabelsi2017deep}.

For ease of implementation, complex-valued layer operations are usually
performed in the rectangular form. Let the input activations be
$A=A_r+iA_i$ and the weights be $W=W_r+iW_i$, where $A_r$ and $W_r$ denote the
real parts and $A_i$ and $W_i$ denote the imaginary parts. The real and
imaginary outputs, denoted as $C_r$ and $C_i$, are computed as
$C_r = A_r W_r - A_i W_i$, $C_i = A_r W_i + A_i W_r$.
Therefore, one complex-valued operation is decomposed into four real-valued
sub-operations, followed by addition and subtraction. This decomposition allows
CVNNs to be implemented using standard real-valued arithmetic units, but it
also increases computation, memory traffic, and scheduling complexity compared
with real-valued networks. These overheads become more challenging when
Monte Carlo Dropout introduces sparse and potentially imbalanced activations, where the real and imaginary parts can take different dropout rates and hence leave different numbers of active values.

\subsection{Bayesian Neural Networks}

Bayesian neural networks estimate predictive uncertainty by treating model
parameters or activations probabilistically. Monte Carlo Dropout offers a practical approximation by enabling dropout during inference and aggregating multiple stochastic forward passes~\cite{gal2016dropout}. This approach is attractive because it can be integrated into existing models.
Quantifying the uncertainty requires repeated stochastic forward passes, which increases computation and memory traffic. Therefore, hardware accelerators have been proposed~\cite{fan2021high, ferianc2021optimizing, fan2022fpga, fan2023monte, zhang2024accelerating}. 
Recent studies have also explored accuracy–uncertainty–efficiency trade-offs through automated design-space exploration~\cite{que2025trustworthy}.
These designs demonstrate the potential of hardware acceleration for uncertainty estimation, but they target real-valued models and do not address the arithmetic and scheduling challenges introduced by complex-valued computation. The prior BayesCVNN work~\cite{zhang2026algorithm} establishes the feasibility of dropout-based uncertainty estimation for complex-valued neural networks and considers heterogeneous real/imaginary dropout configurations; however, its exploration is relatively coarse-grained, employs fixed dropout rates, and does not explicitly exploit dropout-induced activation sparsity in hardware.

In contrast, this work targets efficient BayesCVNN inference by jointly exploring Bayesian-layer configurations and real/imaginary dropout rates. The resulting hybrid sparsity patterns are then mapped onto a runtime-adaptable FPGA accelerator with sparse column-wise execution and mode-aware scheduling.


%% file: 3_1_search.tex
\section{Sparsity-aware exploration framework}\label{sec:explore}

\begin{figure}[htbp]
\centerline{\includegraphics[width=3.4in]{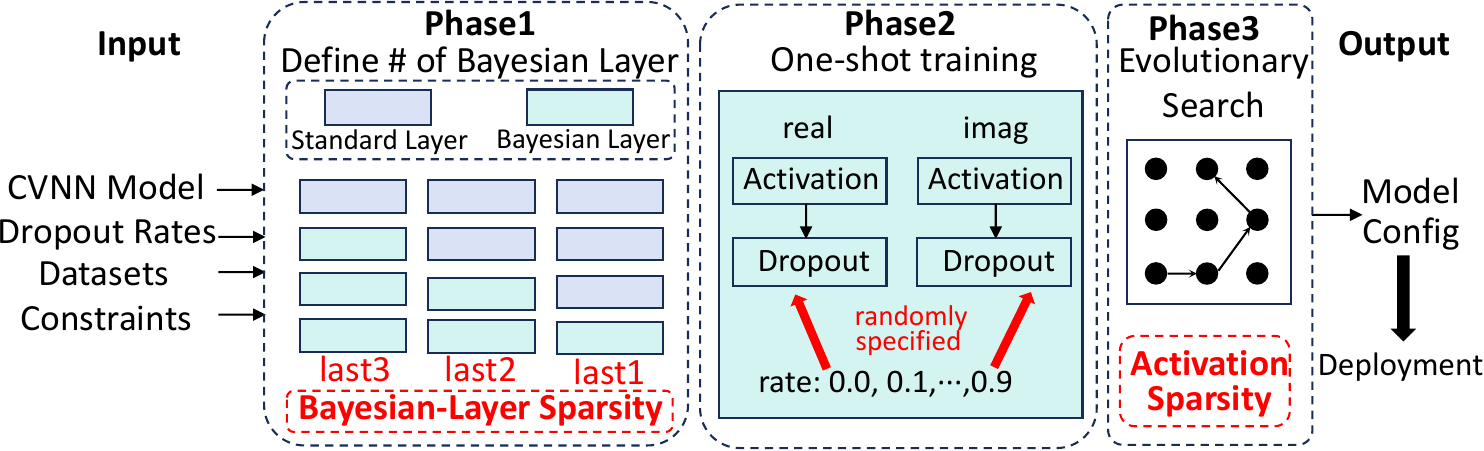}}
\vspace{-10pt} 
\caption{ Sparsity-aware exploration framework. }
\label{fig:3_framework}
\vspace{-0.5cm}
\end{figure}

An overview of the proposed sparsity-aware exploration framework is illustrated in Fig.~\ref{fig:3_framework}, consisting of three phases. 
For targeted scenarios, the inputs include a standard CVNN model and dropout-rate ranges, along with datasets and application-specific constraints.
Given the inputs, the framework aims at exploring BayesCVNN model configurations delivering high performance, considering different types of sparsity, and produces the optimized settings, including the number of Bayesian layers, the dropout rates of real and imaginary parts for each Bayesian layer.
Although this work targets MRF, the framework is general
and can be adapted to wide applications, such as robotics
and autonomous driving.
Note that the search methodology is similar to~\cite{zhang2024hardware,zhang2026algorithm}. Our novelty resides in explicitly considering Bayesian-layer sparsity and activation sparsity in Phase 1 and Phase 3.

\subsection{Bayesian-Layer Sparsity}
Phase 1 specifies the last $N$ layers to be converted
into Bayesian layers, where $N$ is provided
by the design constraint.
For a given model architecture and $N$, multiple variants can be constructed by setting the number of Bayesian layers to $N$, ... $2$, $1$ according to practical demands.
For instance, $N=3$ in Fig.~\ref{fig:3_framework}, there are totally three variants.
This is inspired by prior observations~\cite{kendall2015bayesian,kristiadi2020being, fan2022accelerating} that making only part of
the network Bayesian may even improve algorithmic performance while
avoiding the cost of making the full network
Bayesian, which has been demonstrated in real-valued domains~\cite{fan2022accelerating}. 
Under this configuration, only
a subset of layers performs multiple sampling during Bayesian inference, while the
remaining layers stay as standard deterministic layers.
We refer to this as \emph{Bayesian-layer sparsity}, which determines the number of layers requiring
dropout operations and sampling.

\subsection{One-Shot Training}

After the Bayesian layers are specified, Phase 2 performs one-shot training for all model variants similar to prior paradigms~\cite{guo2020single,zhang2024hardware}. The purpose of this phase is to train a supernet once under stochastic dropout, so that substantial dropout rate configurations
can be evaluated without retraining the model for each configuration. 
During training, dropout is applied to the activations of the selected Bayesian layers, with independent dropout settings for the real and imaginary parts.
One-shot training makes fine-grained
dropout search practical by decoupling weight learning from configuration
evaluation.



\subsection{Dropout-Rate Search}

After one-shot training, Phase 3 searches dropout rate configurations for
the selected Bayesian layers in each model variant. 
The dropout rates applied to real and imaginary activations
affect not only accuracy and uncertainty estimation, but also the activation
sparsity that can be exploited by hardware.

For each Bayesian layer, the framework searches two dropout
rates, one for the real activation and one for the imaginary activation. Both
rates are selected from 0.0 to 0.9.
Thus, each Bayesian layer has $10\times 10=100$ possible real-imaginary
dropout-rate pairs. For $n$ ($n=N, N-1,...,2,1$) Bayesian layers, the total search space is
$100^n=10^{2n}$. When the number of Bayesian layers becomes large, exhaustive enumeration
becomes expensive. This framework uses an evolutionary algorithm to
search the configuration space.
During the search, a candidate is encoded as a chromosome of $2n$ integers, where
each pair represents the real and imaginary dropout rates of one
Bayesian layer. The search initializes a population of candidate chromosomes,
evaluates and selects high-quality
candidates, and then
applies crossover and mutation to generate new candidates. Mutation changes one
or more dropout rates, while crossover exchanges layer-wise real and
imaginary dropout settings between two parent candidates.

%% file: 3_2_compute_engine.tex
\section{Hardware Accelerator}

\subsection{Architecture Overview}

\begin{figure}[htbp]
\centerline{\includegraphics[width=3.2in]{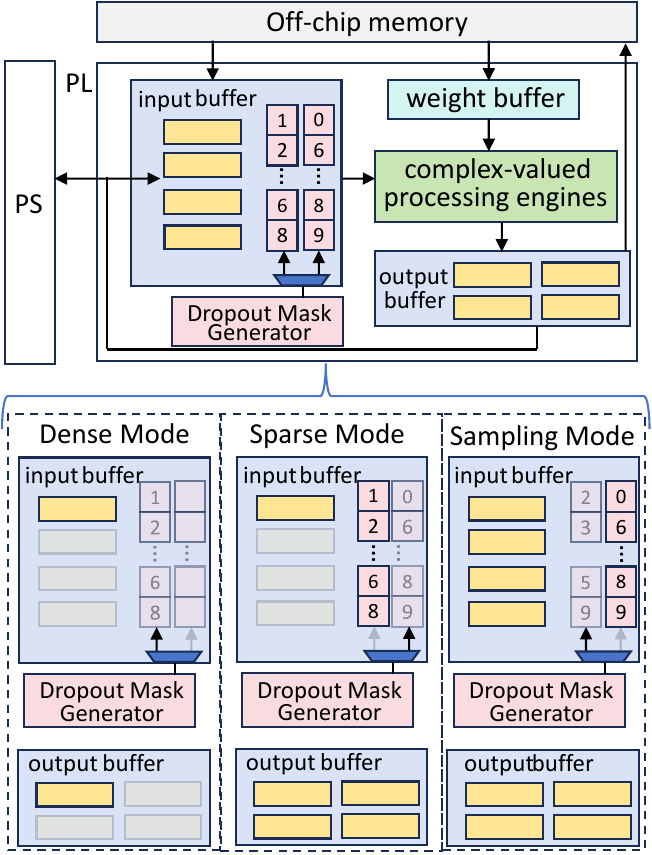}}
\vspace{-10pt}
\caption{Overview of the accelerator design with runtime-adaptable modes.}
\label{fig:3_adaptability}
\vspace{-20pt}
\end{figure}

Fig.~\ref{fig:3_adaptability} illustrates the architecture of the proposed
FPGA accelerator. The processing system (PS) feeds inputs, 
receives the processed results, and controls the launch and termination of the 
accelerator design on the programmable logic (PL) side. 
The core computational modules are complex-valued processing engines.
Model weights are stored in off-chip memory
and loaded into on-chip buffers for layer operations. 
The whole BayesCVNN
is executed layer by layer using the same processing engines.
Since the proposed framework explores the layer sparsity, the produced model configuration may contain hybrid layers, including standard layers and Bayesian
layers.
Standard layers do not require applying dropout masks on the activations, thus involving deterministic and dense operations.
Bayesian layers, in contrast, enable dropout during inference, leading to sparse
execution patterns.
The
accelerator provides runtime adaptability to support tailored execution modes,
as elaborated in Section~\ref{sec:scheduling}.

\subsection{Column-Wise Matrix-Vector Multiplication}

\begin{figure*}[htbp]
\centerline{\includegraphics[width=7.1in]{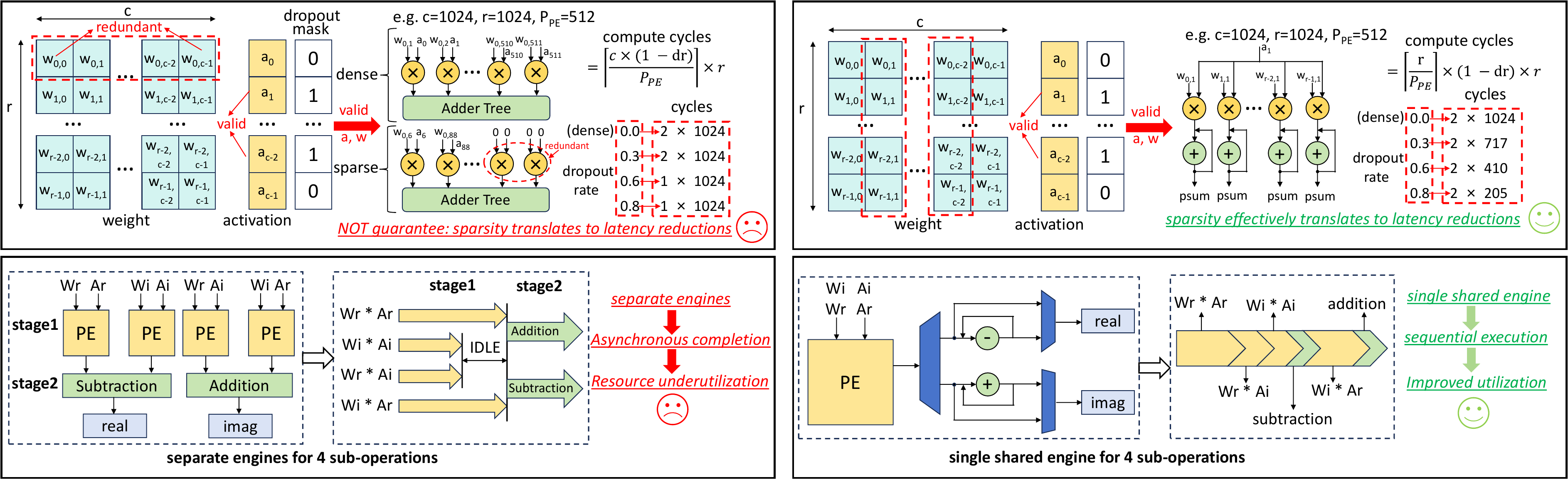}}
\vspace{-10pt}
\caption{Comparisons of sparse MVM execution schemes and complex-valued processing engine architectures.}
\label{fig:3_PEcol}
\end{figure*}

For each input, layer operations mainly involve matrix-vector multiplication.
A conventional implementation adopts a row-wise mapping scheme,
which multiplies the input vector with one matrix row to yield one output
element at a time, as illustrated by the upper-left example in
Fig.~\ref{fig:3_PEcol}.
In Bayesian layers, the elements in activation vectors are dropped randomly.
To skip redundant computation, the row-wise engine
first identifies
the valid activations according to the dropout mask,
then fetches the corresponding valid weights from the current matrix row, and
finally accumulates these products to produce one output element. This process
is repeated for all matrix rows to produce resultant vectors.

Although row-wise execution can skip some arithmetic operations, it does not
guarantee translating activation sparsity into latency reduction with fixed parallelism. The latency of the row-wise execution is determined by the number of
parallel execution rounds required for each output row. If the number of valid
activations after dropout still falls into the same number of rounds, the
latency remains unchanged even though fewer products are computed. 
As shown in Fig.~\ref{fig:3_PEcol}, the dense case and the case with a
0.3 dropout rate require the same number of row-wise execution rounds; 
similar observations also hold for the cases with 0.6 and 0.8 dropout rates.
This is due to the fact that the remaining valid elements are gathered from non-contiguous positions and mapped to the available
parallel lanes. 
Therefore, since dropout rates vary across layers and dropout masks
introduce unstructured sparsity, the row-wise execution scheme cannot guarantee efficient sparsity exploitation for Bayesian layer operations.
Moreover, insufficient concurrency after dropout also leads to underutilization of the computational resources.

To address this issue, the proposed engine employs column-wise MVM~\cite{que2021recurrent}. Instead of
computing one output row at a time, the engine takes one valid activation
element and multiplies it with the corresponding valid weight column. The
partial products are accumulated into the output vector, and this process is
repeated until all valid activation columns are processed. If an
activation is dropped, the entire column update associated with that
activation is redundant, and thus skipped.
As a result,
with column-wise MVM, the hardware parallelism
determines the processing latency of each valid column, while the dropout mask
determines the number of valid columns to be processed. 
Reducing the
number of valid activations directly reduces the number of column update operations. In
the same example shown in Fig.~\ref{fig:3_PEcol}, the actual latency reductions are achieved compared with the row-wise computational scheme. Consequently, unstructured sparsity introduced by dropout translates into latency reduction more
reliably across different dropout rates, exhibiting effective sparsity exploitation.

\subsection{Shared Complex Sub-Operation Engine}

As introduced in Section~\ref{sec:related}, each complex-valued layer operation consists of four sub-operations followed by addition and subtraction on the intermediate results. 
Dropout further complicates this computation.
Since the real and imaginary activations undergo separate dropout masks and
therefore exhibit distinct sparsity patterns, the sub-operations involving real
and imaginary activations can incur imbalanced workloads across the
complex-valued layer operation.

A naive implementation for complex-valued layer operations allocates four
separate compute engines, one for each sub-operation for concurrent execution in Stage 1. 
In Stage 2, the intermediate results are fed to the
addition and subtraction logic. 
However, this design scheme suffers from inefficiency under
distinct sparsity patterns, as shown in Fig.~\ref{fig:3_PEcol}. Distinct
sparsity patterns lead to imbalanced workloads and inconsistent latency among
the sub-operations. 
Since the subsequent
addition and subtraction stage must wait until all
four sub-operations have completed,
engines that finish earlier remain idle
while waiting for the unfinished sub-operations, which causes resource
underutilization and weakens the benefit of latency reductions introduced by the sparsity.

To address this issue, the proposed design employs a single shared compute
engine to perform complex-valued layer operations. Rather than statically
partitioning the available compute resources into four dedicated engines, the
design consolidates these resources into a unified engine. The four sub-operations are therefore executed
in a scheduled sequential order, and their intermediate results are accumulated
through the corresponding addition and subtraction datapath. 
Since no separate
engines complete asynchronously, the design avoids idle waiting caused by
workload imbalance and maintains more stable resource utilization under
distinct real and imaginary sparse patterns.

\subsection{Scheduling within the Shared Engine}
Regarding the detailed execution order of the four sub-operations, since model weights reside in off-chip memory and are loaded into on-chip buffers
during layer execution, minimizing weight traffic is critical for lowering latency and improving
energy efficiency in complex-valued layer operations.
To minimize memory access cost, the two sub-operations, $A_r*W_r$, $A_i*W_r$, are executed first, followed by the remaining two sub-operations, $A_r*W_i$, $A_i*W_i$, which takes advantage of the data reusability of the real and imaginary parts of model weights.

Moreover, the addition and subtraction required by complex-valued arithmetic can be
integrated by controlling accumulator updates through lightweight control logic,
rather than being implemented as a separate second stage. As shown in
Fig.~\ref{fig:3_PEcol}, the products from $A_r W_r$ and $A_i W_r$ are written
directly to the corresponding real and imaginary result buffers as the initial
partial results. 
The remaining products are then combined through the
addition and subtraction datapath. 
$A_r W_i$ is added to the imaginary result, while
$A_i W_i$ is subtracted from the real result. 
For subsequent partial results, the
same addition and subtraction datapath accumulates them into the
existing output buffers. In this way, the proposed scheme reduces weight
traffic and enables streaming complex-valued layer execution with lightweight
control logic.


%% file: 3_3_runtime_adaptive.tex
\section{Scheduling with Runtime-Adaptable Modes}\label{sec:scheduling}

The sparsity-aware framework in Section~\ref{sec:explore} explores the layer sparsity,
producing BayesCVNN configurations that may contain both standard layers and
Bayesian layers.
Performing model prediction with uncertainty estimation requires multiple stochastic sampling.
Each sampling can produce
different dropout masks, resulting in varied sparse
execution patterns.
Repeatedly executing the whole network incurs expensive costs.
This design exploits the layer sparsity to skip redundant computation.
Since the intermediate results of the deterministic layers during the forward pass remain unchanged across sampling, the associated computation is performed only once for each input.
Moreover, to support the hybrid layers, 
the proposed scheduler can switch the datapath according to the layer type and
sampling state, operating in different modes with runtime adaptability.
As shown in Fig.~\ref{fig:3_adaptability}, the accelerator 
supports the dense mode for deterministic computation, and the sparse and sampling modes for sparse computation with multiple sampling. 
For each layer, the scheduler uses
layer-level configuration metadata, including layer dimensions, input and
weight addresses, dropout rates, and the number of samples. Based
on this metadata, the scheduler configures the operating mode  during runtime.

\subsection{Runtime-Adaptable Execution Modes}
\subsubsection{Dense Mode}
\label{subsec:dense_mode}

For standard layers, the accelerator uses the dense mode, disabling the sparse-control path and bypassing the dropout operations.
Standard layers are executed once without multiple sampling, and their outputs are written to the on-chip
input buffer without being written back to off-chip memory.
Furthermore, the dense mode is also applied to the first Bayesian
layer. 
As dropout operations are performed on the output activations of the first Bayesian
layer, the computation is still dense, and the results are reused as the
input activations in the second Bayesian layer, where
 dropout masks
are then applied to these buffered activations.
 Therefore, all computation under dense mode is
performed only once per input, significantly eliminating redundant computation and reducing the overall latency.

\subsubsection{Sparse Mode}
\label{subsec:sparse_mode}

After the standard layers and the first Bayesian layer have been processed,
the scheduler enables the sparse mode for the second Bayesian layer by activating
dropout masks. In the sparse mode, the input activations are cached in a single
input buffer and reused across different sampling. For each sampling, dropout
masks are generated according to the given real and imaginary dropout rates of
the current layer. Since the real and imaginary parts of activations use
different dropout masks, the sparse mode maintains separate valid-index streams for
both parts,
which are consumed by the shared complex processing engines described in the
previous section.
Different from the dense mode, the sparse mode produces multiple stochastic outputs for
the same cached input activation. Therefore, the design uses multiple output
buffers to temporarily store a batch of sampling results, which are generated sequentially, and then transferred back to off-chip memory in batches.

\subsubsection{Sampling Mode}
\label{subsec:sampling_mode}

For the remaining Bayesian layers, the design is configured as Sampling mode.
As the outputs from the second Bayesian layer are stored in off-chip memory,
the input samples are loaded from the off-chip memory. Each input sample undergoes sparse computation using newly generated dropout masks, producing one stochastic output, which will be written back to off-chip memory as well.

In summary, this mode-level control ensures that the required modules are enabled to adapt to demands, hence supporting hybrid BayesCVNN configurations without instantiating
separate hardware modules for dense layers, sparse layers, and sampling.
This runtime-adaptable scheduling allows the accelerator to exploit
sparsity in Bayesian layers while avoiding unnecessary overhead in standard
layers.
By executing different modes for different
layers, the accelerator skips redundant computation
while preserving the ability to produce uncertainty estimates.

\vspace{-5pt}
\subsection{Latency Hiding and Mode Transitions}

Sparse execution introduces control overhead. To prevent these overheads from
dominating the benefit of sparsity, the scheduler optimizes the pipeline to overlap data preparation with computation.

For weight loading, the design adopts ping-pong buffer to overlap data
transfer with computation. Weight loading is overlapped between
the real and imaginary parts of weights within a layer and across consecutive
layers, thereby hiding part of the off-chip weight-loading latency.

The scheduler also overlaps dropout-mask preparation with the previous layer
execution. If the next layer switches to sparse mode, the mask-generation logic
is activated in advance to generate dropout masks and compact them into
valid-index streams. Before the next sparse computation begins, the
valid-index streams have already been prepared and buffered. Similarly, in
sampling mode, dropout-mask generation is enabled ahead of each stochastic run
to prepare the sparse valid-index streams for the next sampling. In this way,
all of the index streams are prepared before they are consumed by the compute engine,
reducing the runtime overhead of sparse execution.

In addition, sparse and sampling modes process a batch of stochastic samples to
reduce repeated weight-loading overhead. Samplings within the same batch can
reuse the loaded weights, improving the weight locality. The batch size is determined by the available on-chip buffer resources. In our design, the batch size in the sampling mode is four.

After all samples are completed, the
outputs are aggregated to obtain the predictive results and uncertainty
estimates. The predictive mean can be used as the final output, while the
variance can be used to represent the uncertainty.

%% file: 4_experiments.tex
\vspace{-5pt}
\section{Experiments}
\label{sec:experiments}

\subsection{Experimental Setup}

We implement the proposed FPGA accelerator targeting the AMD VCK190 evaluation platform. 
Vitis HLS 2024.1 is used for synthesis and implementation.
The accelerator is synthesized as a PL kernel and is controlled by the PS for input transfer, execution launch, and result collection. Model weights are
stored in off-chip memory and loaded into on-chip buffers during layer-by-layer
execution.
The final design is clocked at 200 MHz.
The post-implementation design consumes 251,581 LUTs (27.96\%), 167,429 FFs (9.30\%), 631 DSPs (32.06\%), and 427 BRAMs (44.16\%).

\subsection{Dataset and Model Configurations}


We evaluate the proposed framework on a dataset made from Bloch simulations using State Transition Matrices~\cite{scholand2023quantitative}, which are carried out in Julia~\cite{bezanson2017julia} to generate complex-valued signal evolutions for 2048 parameter combinations randomly drawn from physiologically relevant ranges. The simulations use an MRF sequence with an adiabatic inversion pulse followed by a fast radial gradient echo readout with a sinusoidal flip angle pattern and gradient-spoiling~\cite{bruijnen2020technical}.
The dataset is split into training, validation and test sets in a ratio of 7:1:2. The framework is run separately for each of the four prediction targets: the relaxation-related tissue parameters $R_1$, $R_2$ and $R_2'$, together with $B_1$, which is not a tissue property but a factor accounting for the inhomogeneous strength of the RF transmit field.

The model consists of a six-layer complex-valued backbone followed by a task-specific output head. Five configurable dropout layers are placed after the first five backbone layers. 
The dropout layer settings are determined by the proposed search framework. 
8-bit linear quantization is adopted to improve the hardware
performance. 
The relative quantization error of the searched configurations stays below $3\%$ for both MAE (mean absolute error) and ECE (expected calibration error), demonstrating that quantization preserves algorithmic quality. 
During inference, 128 samples are used to estimate the predictive mean and uncertainty.



\begin{figure*}[htbp]
\centerline{\includegraphics[width=7.0in]{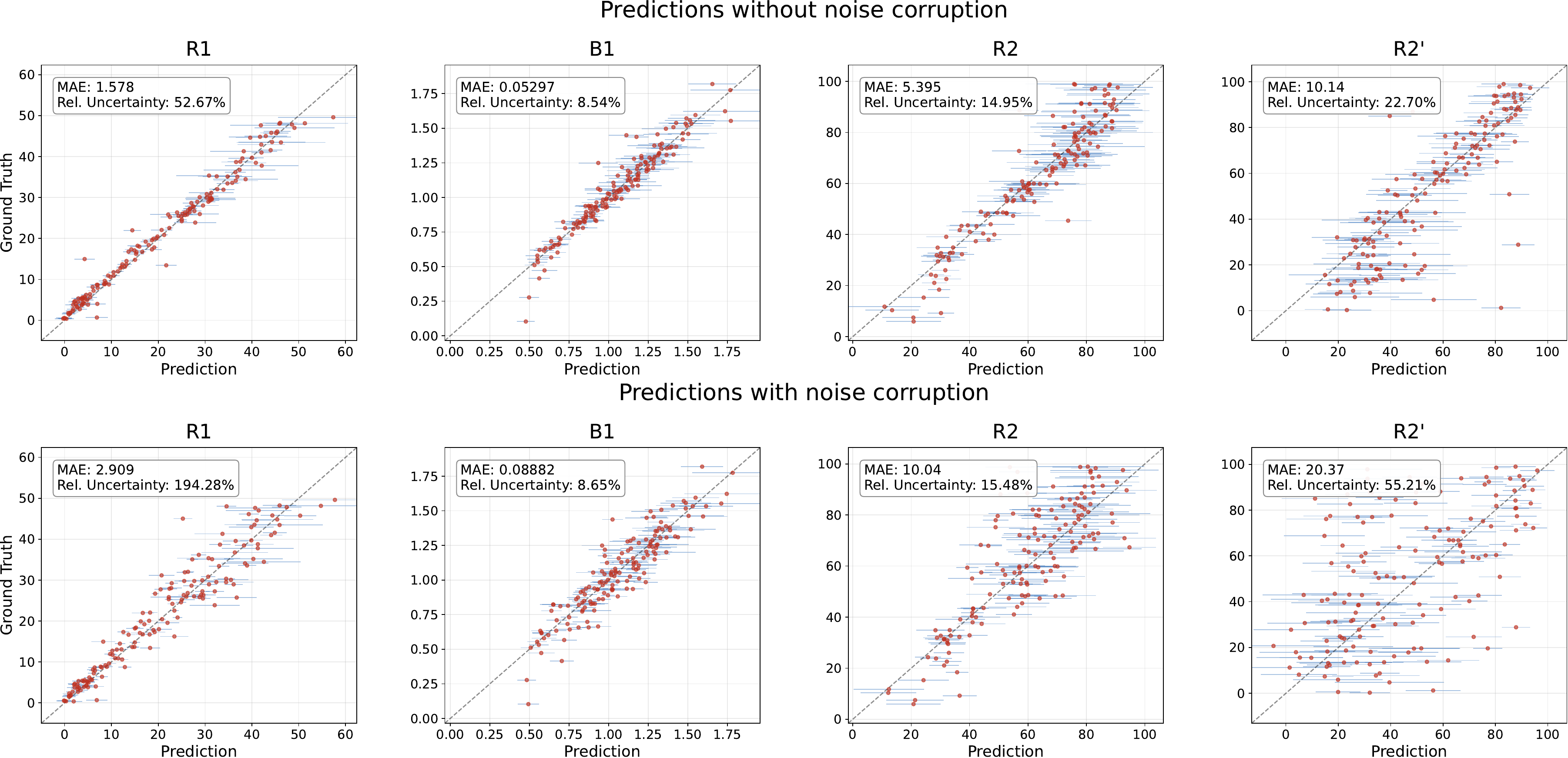}}
\vspace{-10pt}
\caption{BayesCVNN prediction with and without noise corruption.}
\label{fig:4_noise05}
\vspace{-16pt}
\end{figure*}

\vspace{-5pt}
\subsection{Evaluation Metrics}


For algorithmic performance, we evaluate parameter-estimation
accuracy using the MAE of each predicted parameter. Uncertainty calibration is measured using the ECE~\cite{guo2017calibration}. 
Considering the practical scenarios, we add a constraint that predictive uncertainty responds meaningfully to input degradation. We introduce an uncertainty-noise response metric, which evaluates whether the predictive uncertainty increases as the input signal becomes more corrupted.
For each candidate configuration, we evaluate the model under different relative input noise levels: 0 (clean), 0.1, 0.3, and 0.5. At each level, zero-mean complex Gaussian noise is added to the clean input signal, with the real and imaginary components sampled independently and scaled according to the target noise level. Predictive uncertainty is estimated from 128 Monte Carlo Dropout samples. We define relative uncertainty as the predictive standard deviation divided by the absolute predictive mean, averaged over the evaluation samples. The uncertainty-noise response is quantified using the Spearman rank correlation between the noise level and the relative uncertainty. 
We further impose a strict monotonicity constraint, requiring the relative uncertainty to increase along with increased noise levels.

For hardware evaluations, we report latency, power, and energy efficiency. Latency is measured for BayesCVNN inference, including the deterministic complex-valued layers, Monte Carlo Dropout-enabled layers, and multiple sampling. Power is estimated using Xilinx’s BEAM tool on-board. The energy efficiency is derived from the measured latency and consumed energy.







\subsection{Sparsity-Aware Search Results}

\subsubsection{Results Analysis}

We set different optimization aims for the sparsity-aware framework to profile
the searched configurations, as shown in Table~\ref{tab:search_results}.
For each target parameter, the table reports the best configuration statistics
under three aims: minimizing MAE, minimizing ECE, and maximizing the
uncertainty-noise response. The uncertainty-noise aim selects the configuration
whose relative predictive uncertainty increases most consistently with the
input noise level, measured by the Spearman rank correlation between noise level and relative
uncertainty.
The Number of Bayesian Layers reports the enabled dropout layers, where ``last$k$'' denotes that only the last $k$ candidate dropout layers are
enabled for Monte Carlo sampling, while the preceding layers remain deterministic.
The Imbalanced Layers denotes the percentage of enabled Bayesian layers where the real and imaginary branches use different dropout rates. The
Dropout rate $\geq 0.5$ reports the percentage of active non-zero dropout
rates that are no smaller than 0.5.

\vspace{-10pt}
\begin{table}[htbp]
    \centering
    \caption{Sparsity-aware search results for target parameters.}
    \vspace{-5pt}
    \label{tab:search_results}
    {\scriptsize
    \setlength{\tabcolsep}{2.5pt}
    \renewcommand{\arraystretch}{1.08}
    \begin{tabular}{|c|l|c|c|c|}
        \hline
        Prediction & Configuration Statistic & MAE Best & ECE Best & Unc.-Noise Best \\
        \hline
        \multirow{3}{*}{$R_1$} & Number of Bayesian Layers & last5 & last5 & last1 \\
        \cline{2-5}
        & Imbalanced Layers & 100.0\% & 100.0\% & 100.0\% \\
        \cline{2-5}
        & Dropout Rate $\geq 0.5$ & 50.0\% & 50.0\% & 50.0\% \\
        \hline
        \multirow{3}{*}{$B_1$} & Number of Bayesian Layers & last2 & last5 & last1 \\
        \cline{2-5}
        & Imbalanced Layers & 100.0\% & 100.0\% & 100.0\% \\
        \cline{2-5}
        & Dropout Rate $\geq 0.5$ & 100.0\% & 66.7\% & 100.0\% \\
        \hline
        \multirow{3}{*}{$R_2$} & Number of Bayesian Layers & last4 & last5 & last5 \\
        \cline{2-5}
        & Imbalanced Layers & 100.0\% & 100.0\% & 100.0\% \\
        \cline{2-5}
        & Dropout Rate $\geq 0.5$ & 50.0\% & 60.0\% & 60.0\% \\
        \hline
        \multirow{3}{*}{$R_2'$} & Number of Bayesian Layers & last3 & last2 & last2 \\
        \cline{2-5}
        & Imbalanced Layers & 100.0\% & 100.0\% & 100.0\% \\
        \cline{2-5}
        & Dropout Rate $\geq 0.5$ & 66.7\% & 100.0\% & 100.0\% \\
        \hline
    \end{tabular}
    }
\vspace{-10pt}
\end{table}


Three observations drawn from the results back up our assumption and motivation.
First, the optimal Bayesian-layer sparsity is
target- and objective-dependent. The selected configurations range from last1
to last5, indicating that a fixed number of Bayesian layers cannot consistently
satisfy all accuracy, calibration, and uncertainty objectives. Incorporating Bayesian-layer sparsity into the search framework is justified.
Moreover,
dropout rates no smaller than 0.5 frequently
appear in the best configurations, suggesting that the searched models expose substantial activation sparsity. Developing customized hardware support to exploit the activation sparsity can bring performance gains.
In addition,
the identified configurations consistently exhibit imbalanced dropout rates for real and imaginary parts.
Mitigating resource underutilization caused by imbalanced workloads in hardware design is critical.

\subsubsection{Practical Applications}



For practical medical fingerprint scenarios, we search model configurations considering MAE and ECE with constraints requiring relative predictive
uncertainty to increase monotonically with input noise, ensuring that uncertainty estimates are noise-sensitive, aligning with practical demands.
Among configurations satisfying these constraints, candidates are further
ranked according to MAE and ECE. Therefore, the
selected configuration strikes a balance between prediction
accuracy and calibration quality.

Fig.~\ref{fig:4_noise05} illustrates the practical
applications of predictions with uncertainty estimates in MRF. In real
clinical or experimental deployments, the acquired fingerprints can be
corrupted by noise, while the ground-truth parameters are generally
unavailable at inference time. In such cases, a deterministic model may produce an overconfident parameter estimate, but the user has limited information
about whether the prediction should be trusted. In contrast, BayesCVNNs provide predictive
uncertainty through multiple stochastic forward passes without
requiring ground-truth labels during inference. Therefore, high-uncertainty
outputs can be treated as unreliable cases that require human expert inspection,
repeat acquisition, or downstream correction, while low-uncertainty outputs can
support more automated estimation.

\subsection{Comparison with GPU and Related Work}

Table~\ref{tab:gpu_comparison} compares the proposed FPGA accelerator with GPU implementations under the same searched model configurations.
The batch size is set to 1 for all models on the evaluated hardware platforms following~\cite{fan2021high,fan2022fpga}.
We measure the performance of both naive GPU implementations and GPU implementations exploiting Bayesian-layer sparsity, denoted with the \_L suffix.
The latency for 128 samplings is reported, and the energy cost is calculated as the energy consumed per input.
In terms of speed, the proposed FPGA design achieves 1.09$\times$$\sim$3.25$\times$ speedup over the naive GPU implementations and comparable execution speed over the sparsity-exploiting GPU implementations across the four prediction target parameters.
Moreover, the FPGA accelerator consumes only 11.3\% of the GPU power, representing a substantial power reduction.
Consequently, compared with the naive GPU implementations, the proposed design reduces the energy cost by 9.7$\times$$\sim$28.8$\times$.
When compared with the sparsity-exploiting GPU implementations, it still achieves energy cost reductions of 8.7$\times$$\sim$11.0$\times$.
These performance gains are attributed to efficient sparsity exploration and exploitation.
The automated search framework identifies Bayesian-layer sparsity and activation sparsity, which are exploited in the customized
hardware via skipping a substantial amount of redundant computation.

\begin{table}[htbp]
    \vspace{-10pt}
    \centering
    \caption{FPGA design vs. GPU implementation performance.}
    \vspace{-5pt}
    \label{tab:gpu_comparison}
    {\scriptsize
    \setlength{\tabcolsep}{3.0pt}
    \renewcommand{\arraystretch}{1.08}
    \begin{tabular}{|l|c|c|c|c|c|c|c|c|}
        \hline
        & \multicolumn{4}{c|}{GPU} & \multicolumn{4}{c|}{Ours} \\
        \hline
        Platform & \multicolumn{4}{c|}{GeForce RTX 3090 Ti} & \multicolumn{4}{c|}{AMD VCK190} \\
        \hline
        Frequency & \multicolumn{4}{c|}{1.40~GHz} & \multicolumn{4}{c|}{200~MHz} \\
        \hline
        Technology & \multicolumn{4}{c|}{8~nm} & \multicolumn{4}{c|}{7~nm} \\
        \hline
        Power (W) & \multicolumn{4}{c|}{128.3} & \multicolumn{4}{c|}{14.5} \\
        \hline
        Target & $R_1$ & $B_1$ & $R_2$ & $R_2'$ & $R_1$ & $B_1$ & $R_2$ & $R_2'$ \\
        \hline
        Latency (ms) & 481.5 & 487.4 & 522.6 & 488.1
        & \multirow{2}{*}{148.1} & \multirow{2}{*}{211.1} & \multirow{2}{*}{476.7} & \multirow{2}{*}{219.1} \\
        \cline{1-5}
        Latency\_L (ms) & 178.1 & 257.3 & 472.4 & 272.7
        & & & & \\
        \hline
        EnergyCost (J/input) & 61.8 & 62.5 & 67.0 & 62.6
        & \multirow{2}{*}{2.2} & \multirow{2}{*}{3.1} & \multirow{2}{*}{6.9} & \multirow{2}{*}{3.2} \\
        \cline{1-5}
        EnergyCost\_L (J/input) & 22.9 & 33.0 & 60.6 & 34.9
        & & & & \\
        \hline
        
    \end{tabular}
    }
\end{table}

To further demonstrate the benefits of the proposed hardware architecture and
optimization framework as a whole, we also compare this work against the prior BayesCVNN accelerator~\cite{zhang2026algorithm} as shown in Table~\ref{tab:related_comparison}.
The optimization in~\cite{zhang2026algorithm} primarily targets complex-valued convolutions and only considers heterogeneity of real and imaginary configurations, without fine-grained sparsity exploitation or customized hardware support.
Since the targeted model is different, it is difficult to make a direct comparison.
Since~\cite{zhang2026algorithm} reports the hardware performance of the complex-valued LeNet, we use effective throughput, defined as FLOPs divided by
latency, as a metric for comparison, 
suggesting that the proposed algorithm-hardware co-design achieves a higher realized compute rate.

\begin{table}[htbp]
    \vspace{-10pt}
    \centering
    \caption{Comparison with Prior BayesCVNN Acceleration.}
    \label{tab:related_comparison}
    {\scriptsize
    \setlength{\tabcolsep}{2.0pt}
    \renewcommand{\arraystretch}{1.08}
    \begin{tabular}{|l|c|c|c|}
        \hline
        Design & Model Type & Sparsity-Aware & Effective Throughput (GFLOPs/s) \\
        \hline
        ~\cite{zhang2026algorithm} & BayesCV-Conv & No & 12.3 \\
        \hline
        Ours & BayesCV-FC & Yes & 53.2 \\
        \hline
    \end{tabular}
    }
    \vspace{-0.7cm}
\end{table}

\subsection{Ablation Study}

\begin{figure}[htbp]
\centerline{\includegraphics[width=3.4in]{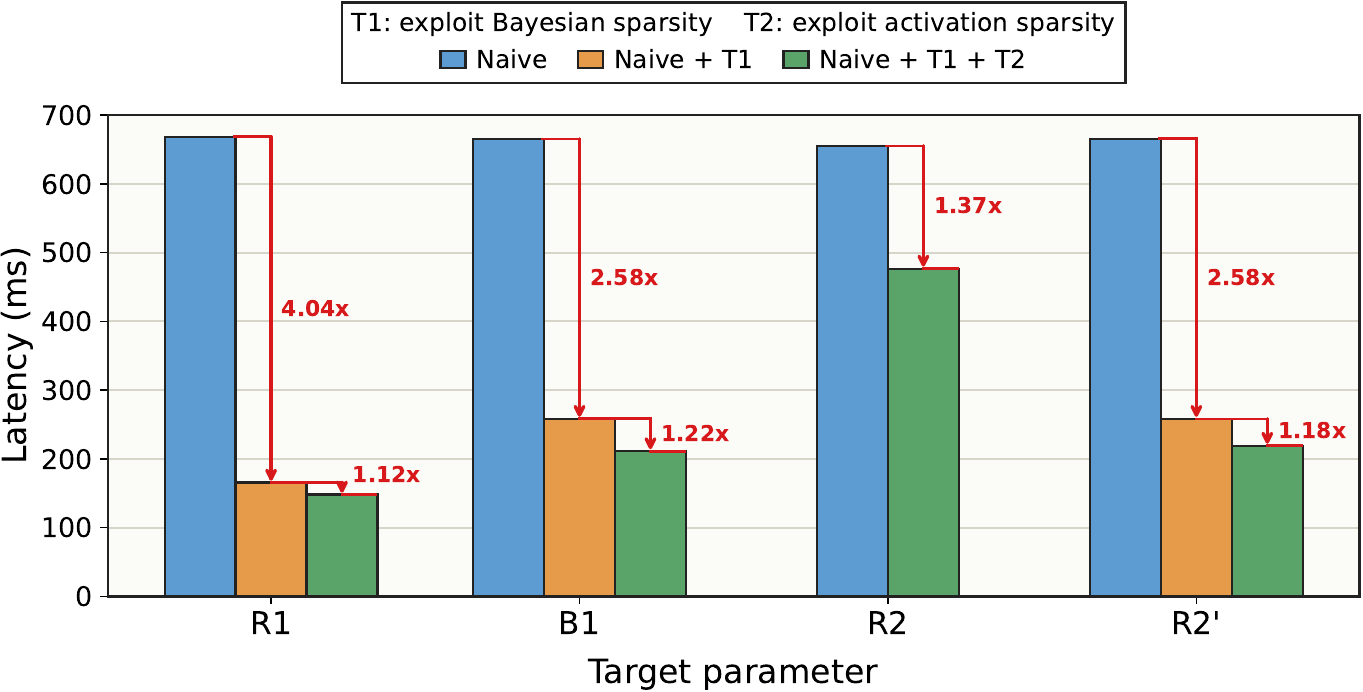}}
\vspace{-10pt} 
\caption{Ablation study on Bayesian-layer and activation sparsity exploitation.}
\label{fig:4_ablations}
\end{figure}

To evaluate the effect of exploiting Bayesian-layer sparsity and activation
sparsity, we conduct ablation experiments as shown in
Fig.~\ref{fig:4_ablations}. The naive baseline executes all model layers, involving fully dense computation. With
\emph{T1: Bayesian-layer sparsity exploitation} enabled, only the selected Bayesian layers
are executed with multiple sampling, while the remaining front layers are
executed once in deterministic mode. This reduces redundant layer computation and achieves an average 3.06$\times$ speedup.
With \emph{T2: activation sparsity exploitation} further enabled, the hardware
skips redundant operations introduced by dropout operations in the Bayesian
layers. This provides an average 1.22$\times$ speedup over the T1-only design. The improvement is
target-dependent because different searched configurations use different
numbers of Bayesian layers and varied dropout rates for real and imaginary parts, leading
to different amounts of exploitable sparsity. 
Overall, the ablation study demonstrates the effectiveness of both sparsity-exploitation techniques, which reduce the number of layers requiring stochastic
sampling, and accelerate the sparse computation in Bayesian layer operations.


%% file: 5_conclusion.tex
\section{Conclusion}

This paper presents a framework for acceleration of dropout-based BayesCVNNs via sparsity exploration and exploitation for MRF. 
On the algorithmic side, the proposed
framework explicitly explores Bayesian-Layer sparsity and activation sparsity,
selecting target-dependent configurations under specific accuracy and uncertainty objectives. On the hardware side, the FPGA
accelerator employs column-wise sparse MVM with runtime-adaptable scheduling to exploit the searched sparsity in
hybrid standard and Bayesian layers.
The experimental results show that the searched configurations
vary across different tasks. Compared
with GPU execution, the proposed FPGA accelerator achieves faster speed while consuming less power. 
Further work will study how our approach can be supported 
in MRF systems as well as in other applications that involve
complex-valued data.

\section*{Acknowledgment}
The support of the UK EPSRC (Grants EP/V028251/1, EP/S030069/1, and
EP/X036006/1), UKRI (Grant 256), KIAT and AMD is gratefully acknowledged.

%% file: _reference.bib
@article{ma2013magnetic,
  title={Magnetic resonance fingerprinting},
  author={Ma, Dan and Gulani, Vikas and Seiberlich, Nicole and Liu, Kecheng and Sunshine, Jeffrey L and Duerk, Jeffrey L and Griswold, Mark A},
  journal={Nature},
  volume={495},
  number={7440},
  pages={187--192},
  year={2013},
  publisher={Nature Publishing Group UK London}
}

@article{panda2017magnetic,
  title={Magnetic resonance fingerprinting--an overview},
  author={Panda, Ananya and Mehta, Bhairav B and Coppo, Simone and Jiang, Yun and Ma, Dan and Seiberlich, Nicole and Griswold, Mark A and Gulani, Vikas},
  journal={Current Opinion in Biomedical Engineering},
  volume={3},
  pages={56--66},
  year={2017},
  publisher={Elsevier}
}

@article{ding2021current,
  title={Current applications and future development of magnetic resonance fingerprinting in diagnosis, characterization, and response monitoring in cancer},
  author={Ding, Hao and Velasco, Carlos and Ye, Huihui and Lindner, Thomas and Grech-Sollars, Matthew and O'Callaghan, James and Hiley, Crispin and Chouhan, Manil D and Niendorf, Thoralf and Koh, Dow-Mu and others},
  journal={Cancers},
  volume={13},
  number={19},
  pages={4742},
  year={2021},
  publisher={MDPI}
}

@article{van2021quantitative,
  title={Quantitative magnetic resonance imaging for biological image-guided adaptive radiotherapy},
  author={Van Houdt, Petra J and Yang, Yingli and Van der Heide, Uulke A},
  journal={Frontiers in Oncology},
  volume={10},
  pages={615643},
  year={2021},
  publisher={Frontiers Media SA}
}

@article{aldawsari2023role,
  title={The role and potential of using quantitative {MRI} biomarkers for imaging guidance in brain cancer radiotherapy treatment planning: A systematic review},
  author={Aldawsari, Abeer M and Al-Qaisieh, Bashar and Broadbent, David A and Bird, David and Murray, Louise and Speight, Richard},
  journal={Physics and Imaging in Radiation Oncology},
  volume={27},
  pages={100476},
  year={2023},
  publisher={Elsevier}
}

@inproceedings{virtue2017better,
  title={Better than real: Complex-valued neural nets for {MRI} fingerprinting},
  author={Virtue, Patrick and Stella, X Yu and Lustig, Michael},
  booktitle={2017 {IEEE} International Conference on Image Processing ({ICIP})},
  pages={3953--3957},
  year={2017},
  organization={IEEE}
}

@article{cole2021analysis,
  title={Analysis of deep complex-valued convolutional neural networks for {MRI} reconstruction and phase-focused applications},
  author={Cole, Elizabeth and Cheng, Joseph and Pauly, John and Vasanawala, Shreyas},
  journal={Magnetic Resonance in Medicine},
  volume={86},
  number={2},
  pages={1093--1109},
  year={2021},
  publisher={Wiley Online Library}
}

@article{trabelsi2017deep,
  title={Deep complex networks},
  author={Trabelsi, Chiheb and Bilaniuk, Olexa and Zhang, Ying and Serdyuk, Dmitriy and Subramanian, Sandeep and Santos, Joao Felipe and Mehri, Soroush and Rostamzadeh, Negar and Bengio, Yoshua and Pal, Christopher J},
  journal={arXiv preprint arXiv:1705.09792},
  year={2017}
}

@article{kendall2017uncertainties,
  title={What uncertainties do we need in {Bayesian} deep learning for computer vision?},
  author={Kendall, Alex and Gal, Yarin},
  journal={Advances in Neural Information Processing Systems},
  volume={30},
  year={2017}
}

@article{ovadia2019can,
  title={Can you trust your model's uncertainty? Evaluating predictive uncertainty under dataset shift},
  author={Ovadia, Yaniv and Fertig, Emily and Ren, Jie and Nado, Zachary and Sculley, David and Nowozin, Sebastian and Dillon, Joshua and Lakshminarayanan, Balaji and Snoek, Jasper},
  journal={Advances in Neural Information Processing Systems},
  volume={32},
  year={2019}
}

@inproceedings{guo2017calibration,
  title={On calibration of modern neural networks},
  author={Guo, Chuan and Pleiss, Geoff and Sun, Yu and Weinberger, Kilian Q},
  booktitle={International Conference on Machine Learning},
  pages={1321--1330},
  year={2017},
  organization={PMLR}
}

@inproceedings{guo2020single,
  title={Single path one-shot neural architecture search with uniform sampling},
  author={Guo, Zichao and Zhang, Xiangyu and Mu, Haoyuan and Heng, Wen and Liu, Zechun and Wei, Yichen and Sun, Jian},
  booktitle={European Conference on Computer Vision},
  pages={544--560},
  year={2020},
  organization={Springer}
}

@article{zou2023review,
  title={A review of uncertainty estimation and its application in medical imaging},
  author={Zou, Ke and Chen, Zhihao and Yuan, Xuedong and Shen, Xiaojing and Wang, Meng and Fu, Huazhu},
  journal={Meta-Radiology},
  volume={1},
  number={1},
  pages={100003},
  year={2023},
  publisher={Elsevier}
}

@article{seoni2023application,
  title={Application of uncertainty quantification to artificial intelligence in healthcare: A review of last decade (2013--2023)},
  author={Seoni, Silvia and Jahmunah, Vicnesh and Salvi, Massimo and Barua, Prabal Datta and Molinari, Filippo and Acharya, U Rajendra},
  journal={Computers in Biology and Medicine},
  volume={165},
  pages={107441},
  year={2023},
  publisher={Elsevier}
}

@article{faghani2023quantifying,
  title={Quantifying uncertainty in deep learning of radiologic images},
  author={Faghani, Shahriar and Moassefi, Mana and Rouzrokh, Pouria and Khosravi, Bardia and Baffour, Francis I and Ringler, Michael D and Erickson, Bradley J},
  journal={Radiology},
  volume={308},
  number={2},
  pages={e222217},
  year={2023},
  publisher={Radiological Society of North America}
}

@inproceedings{blundell2015weight,
  title={Weight uncertainty in neural network},
  author={Blundell, Charles and Cornebise, Julien and Kavukcuoglu, Koray and Wierstra, Daan},
  booktitle={International Conference on Machine Learning},
  pages={1613--1622},
  year={2015},
  organization={PMLR}
}

@inproceedings{gal2016dropout,
  title={Dropout as a {Bayesian} approximation: Representing model uncertainty in deep learning},
  author={Gal, Yarin and Ghahramani, Zoubin},
  booktitle={International Conference on Machine Learning},
  pages={1050--1059},
  year={2016},
  organization={PMLR}
}

@article{que2021recurrent,
  title={Recurrent neural networks with column-wise matrix--vector multiplication on {FPGAs}},
  author={Que, Zhiqiang and Nakahara, Hiroki and Nurvitadhi, Eriko and Boutros, Andrew and Fan, Hongxiang and Zeng, Chenglong and Meng, Jiuxi and Tsoi, Kuen Hung and Niu, Xinyu and Luk, Wayne},
  journal={IEEE Transactions on Very Large Scale Integration (VLSI) Systems},
  volume={30},
  number={2},
  pages={227--237},
  year={2021},
  publisher={IEEE}
}

@article{fan2021high,
  title={High-performance {FPGA}-based accelerator for {Bayesian} neural networks},
  author={Fan, Hongxiang and Ferianc, Martin and Rodrigues, Miguel and Zhou, Hongyu and Niu, Xinyu and Luk, Wayne},
  journal={arXiv preprint arXiv:2105.09163},
  year={2021}
}

@inproceedings{ferianc2021optimizing,
  title={Optimizing {Bayesian} recurrent neural networks on an {FPGA}-based accelerator},
  author={Ferianc, Martin and Que, Zhiqiang and Fan, Hongxiang and Luk, Wayne and Rodrigues, Miguel},
  booktitle={2021 International Conference on Field-Programmable Technology ({ICFPT})},
  pages={1--10},
  year={2021},
  organization={IEEE}
}

@article{fan2022fpga,
  title={{FPGA}-based acceleration for {Bayesian} convolutional neural networks},
  author={Fan, Hongxiang and Ferianc, Martin and Que, Zhiqiang and Liu, Shuanglong and Niu, Xinyu and Rodrigues, Miguel RD and Luk, Wayne},
  journal={IEEE Transactions on Computer-Aided Design of Integrated Circuits and Systems},
  volume={41},
  number={12},
  pages={5343--5356},
  year={2022},
  publisher={IEEE}
}

@inproceedings{fan2023monte,
  title={When Monte-Carlo dropout meets multi-exit: Optimizing {Bayesian} neural networks on {FPGA}},
  author={Fan, Hongxiang and Chen, Mark and Castelli, Liam and Que, Zhiqiang and Li, He and Long, Kenneth and Luk, Wayne},
  booktitle={2023 60th {ACM}/{IEEE} Design Automation Conference ({DAC})},
  pages={1--6},
  year={2023},
  organization={IEEE}
}

@article{fan2022accelerating,
  title={Accelerating {Bayesian} neural networks via algorithmic and hardware optimizations},
  author={Fan, Hongxiang and Ferianc, Martin and Que, Zhiqiang and Niu, Xinyu and Rodrigues, Miguel and Luk, Wayne},
  journal={IEEE Transactions on Parallel and Distributed Systems},
  volume={33},
  number={12},
  pages={3387--3399},
  year={2022},
  publisher={IEEE}
}

@inproceedings{zhang2024accelerating,
  title={Accelerating {MRI} uncertainty estimation with mask-based {Bayesian} neural network},
  author={Zhang, Zehuan and Genci, Matej and Fan, Hongxiang and Wetscherek, Andreas and Luk, Wayne},
  booktitle={2024 {IEEE} 35th International Conference on Application-Specific Systems, Architectures and Processors ({ASAP})},
  pages={107--115},
  year={2024},
  organization={IEEE}
}

@inproceedings{zhang2024hardware,
  title={Hardware-aware neural dropout search for reliable uncertainty prediction on {FPGA}},
  author={Zhang, Zehuan and Fan, Hongxiang and Chen, Hao and Dudziak, Lukasz and Luk, Wayne},
  booktitle={Proceedings of the 61st {ACM}/{IEEE} Design Automation Conference},
  pages={1--6},
  year={2024}
}

@inproceedings{zhang2026algorithm,
  title={Algorithm and hardware co-design for efficient complex-valued uncertainty estimation},
  author={Zhang, Zehuan and Chen, Mark and Li, He and Luk, Wayne},
  booktitle={Proceedings of the 63rd {ACM}/{IEEE} Design Automation Conference},
  pages={1--6},
  year={2026}
}

@article{kendall2015bayesian,
  title={{Bayesian SegNet}: Model uncertainty in deep convolutional encoder-decoder architectures for scene understanding},
  author={Kendall, Alex and Badrinarayanan, Vijay and Cipolla, Roberto},
  journal={arXiv preprint arXiv:1511.02680},
  year={2015}
}

@inproceedings{kristiadi2020being,
  title={Being {Bayesian}, even just a bit, fixes overconfidence in {ReLU} networks},
  author={Kristiadi, Agustinus and Hein, Matthias and Hennig, Philipp},
  booktitle={International Conference on Machine Learning},
  pages={5436--5446},
  year={2020},
  organization={PMLR}
}

@article{scholand2023quantitative,
  title={Quantitative {MRI} by nonlinear inversion of the {Bloch} equations},
  author={Scholand, Nick and Wang, Xiaoqing and Roeloffs, Volkert and Rosenzweig, Sebastian and Uecker, Martin},
  journal={Magnetic Resonance in Medicine},
  volume={90},
  number={2},
  pages={520--538},
  year={2023},
  publisher={Wiley Online Library}
}

@article{bezanson2017julia,
  title={{Julia}: A fresh approach to numerical computing},
  author={Bezanson, Jeff and Edelman, Alan and Karpinski, Stefan and Shah, Viral B},
  journal={SIAM Review},
  volume={59},
  number={1},
  pages={65--98},
  year={2017},
  publisher={SIAM}
}

@article{bruijnen2020technical,
  title={Technical feasibility of magnetic resonance fingerprinting on a 1.5 {T} {MRI}-linac},
  author={Bruijnen, Tom and van der Heide, Oscar and Intven, Martijn PW and Mook, Stella and Lagendijk, Jan JW and Van den Berg, Cornelis AT and Tijssen, Rob HN},
  journal={Physics in Medicine \& Biology},
  volume={65},
  number={22},
  pages={22NT01},
  year={2020},
  publisher={IOP Publishing}
}

@inproceedings{que2025trustworthy,
  title={{Trustworthy deep learning acceleration with customizable design flow automation}},
  author={Que, Zhiqiang and Fan, Hongxiang and Figueiredo, Gabriel and Guo, Ce and Luk, Wayne and Yasudo, Ryota and Motomura, Masato},
  booktitle={Proceedings of the 15th International Symposium on Highly Efficient Accelerators and Reconfigurable Technologies},
  pages={1--13},
  year={2025}
}
